%% file: main.tex
\documentclass[10pt,twocolumn,letterpaper]{article}
\input{preamble}

\title{When Does Surrounding Traffic Help\\Vehicle Re-Identification?}
\author{%
  Seungjin Kim \qquad Roger Figueroa Quintero \qquad Vinit Katariya\\[0.5ex]
  Department of Electrical and Computer Engineering\\
  University of Wyoming\\
  {\tt\small \{skim27, rquinter, vkatariy\}@uwyo.edu}
}
\date{}

\begin{document}
\maketitle
\input{sections/abstract}

\input{sections/introduction}
\input{sections/related_work}
\input{sections/method}
\input{sections/experimental_setup}
\input{sections/results}
\input{sections/conclusion}

\clearpage
\input{appendix/llm_usage}
{\small
\bibliographystyle{ieeenat_fullname}
\bibliography{references}
}
\clearpage
\maketitlesupplementary
\appendix
\input{appendix/method_details}
\input{appendix/evaluation_details}
\input{appendix/additional_results}
\end{document}

%% file: preamble.tex
\usepackage[pagenumbers]{cvpr}
\usepackage[T1]{fontenc}
\usepackage[utf8]{inputenc}
\definecolor{cvprblue}{rgb}{0.21,0.49,0.74}
\usepackage[pagebackref,breaklinks,colorlinks,allcolors=cvprblue]{hyperref}
\usepackage{enumitem}
\usepackage{colortbl}
\usepackage{multirow}
\definecolor{mapstrong}{rgb}{0.80,0.92,0.82}
\definecolor{mapsmall}{rgb}{1.00,0.95,0.78}
\definecolor{mapnone}{rgb}{0.93,0.93,0.93}
\input{macros}

%% file: sections/abstract.tex
\begin{abstract}
Can the traffic around a vehicle help to identify it across cameras?
Vehicle re-identification finds the same vehicle in different cameras,
mostly by how it looks, and this often fails when many vehicles look
alike. The vehicles that travel next to it, its neighbors, can help: two
sightings that have the same neighbors, in similar positions, likely show
the same vehicle. We introduce PEAT, which adds two cues to an existing
appearance encoder: the transit time between two cameras, and the
neighbors. PEAT finds which neighbors in the two cameras are the same
vehicle, lets some remain unmatched, and scores how much each match
supports or weakens the candidate, using how the neighbors look and how
they move relative to the vehicle. Standard benchmarks keep each vehicle
and not the vehicles around it, so we build evaluations from multi-camera
traffic video that keep them. PEAT improves all twelve appearance encoders
that we test, on all four evaluation sets. The gains are large where
vehicles keep the same neighbors across cameras and small where they
rarely do. Neighbors help most when a vehicle has
look-alikes, and the gain grows with the number of neighbors seen in both
cameras.
\end{abstract}

%% file: sections/introduction.tex
\section{Introduction}
\label{sec:introduction}

\begin{figure}[!t]
\centering
\includegraphics[width=\columnwidth]{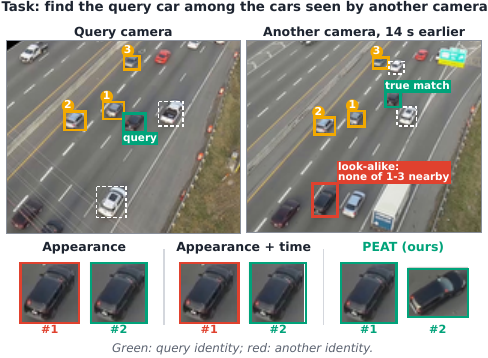}
\caption{\textbf{Surrounding traffic separates look-alike vehicles}
(illustration). In this Interstate~24 example, green marks the true
match and red marks the look-alike. The numbered vehicles appear near
both the query and the true match. The bottom row compares rankings by
appearance, appearance plus transit time, and PEAT.}
\label{fig:teaser}
\end{figure}

Vehicle re-identification (Re-ID) aims to find the same vehicle across
cameras. Existing methods compare images cropped around the target
vehicle~\cite{liu2016vehicleid,meng2020pven,he2021transreid,li2023clipreid},
and transit-time scores assess whether a candidate could have made the
trip between cameras~\cite{liu2016progressive,wang2017orientation,shen2017path}.
In \cref{fig:teaser}, two look-alike cars appear at the same time in the
other camera. Appearance and transit time rank the wrong car first. Three
vehicles seen near the query also appear near its true match. Comparing
the traffic around each candidate moves the true match to the top.

Multi-camera trackers have used the vehicles traveling near a target, its
\emph{neighbors}, to refine associations by matching their appearance or
counting neighbor matches~\cite{chung2022contextual,liu2022intervehicle}.
A correctly matched neighbor can provide different evidence for different
candidates. Consider two similar cars traveling alongside the same truck.
The truck can be recognized in both views and counted as a neighbor of
either candidate. Its position and motion relative to the query can agree
more closely with its position and motion relative to one candidate. We
ask how much evidence of this kind adds to appearance and transit time,
and when it helps.

We introduce Pair Evidence with Appearance and Transit (\textbf{PEAT}),
which adds transit time and a learned score from surrounding traffic to an
appearance encoder (\cref{fig:retrieval_pipeline}). Its neighbor matcher,
\emph{pair evidence} (PE), estimates which neighbors correspond across
views using their appearance and their position and velocity relative to
the target. Because traffic changes between cameras, PE allows neighbors
to remain unmatched~\cite{sarlin2020superglue} and gives less weight to
unlikely correspondences. A separate learned score determines how strongly
each possible correspondence supports or weakens the target match.

Common crop-based Re-ID benchmarks retain target images and
metadata~\cite{liu2016vehicleid,liu2016progressive}, leaving out the
surrounding traffic needed to evaluate this cue. We construct four
retrieval evaluation sets from three multi-camera datasets,
I24-3D~\cite{gloudemans2023i24}, Synthehicle~\cite{herzog2023synthehicle}
and CityFlow~\cite{tang2019cityflow}, using annotated vehicle tracks and
ground-plane positions. Each query and candidate is a \emph{tracklet}, a
sequence of observations of one vehicle within one camera. To measure what
surrounding traffic contributes, we add PE while keeping the appearance
scores, transit-time scores, and candidate lists fixed.

PEAT improves mean average precision (mAP) over target appearance alone
for all twelve tested encoders on all four evaluation sets
(\cref{tab:encoders}). Adding PE to appearance and transit time raises
average mAP by 17.7--24.3 points on I24-3D and Synthehicle. The gain is
smaller on CityFlow, where true matches rarely share neighbors. Where
neighbors often reappear, the gains are larger for queries with
look-alikes, and the improvement in ranking a true match above every false
candidate grows as more of its neighbors reappear across cameras. The
learned score also matters: when PE only sums how strongly the neighbors
are matched, mAP drops on I24-3D and Synthehicle (\cref{tab:ablation}).

%% file: sections/related_work.tex
\section{Related Work}
\label{sec:related_work}

\textbf{Appearance-based vehicle Re-ID.}
Appearance-based methods learn visual features that distinguish the target
vehicle across camera views. Attention, pose and part-alignment methods
address viewpoint
changes~\cite{zhou2018vami,khorramshahi2019aaver,tang2019pamtri,meng2020pven,qian2022ufdn}.
Transformers and graph-based models relate patches or regions of the
target image~\cite{he2021transreid,shen2023git,zhao2021hrcn}. Other work
improves the training data, the loss or the architecture of a general
Re-ID
model~\cite{luo2019bag,zheng2021vehiclenet,he2020fastreid,zhou2023adasp,almeida2023mbr},
and recent encoders start from large-scale
pretraining~\cite{wang2025vehiclemae,li2023clipreid,li2023pclclip,psalta2026pbr}.
Appearance still changes with conditions such as day and
night~\cite{li2024daynight}. Re-ranking methods refine a ranking with the
nearest neighbors of each image in feature
space~\cite{zhong2017reranking,yang2025chebgr,ji2021cagcn}; these are
similar images in the gallery, not vehicles that travel near the target.
All of these methods rely on appearance. We add transit time and neighbors to twelve of these encoders
(\cref{tab:encoders}) and measure what the neighbors contribute.

\textbf{Spatiotemporal evidence.}
Observation times and camera locations help assess whether two
observations could show the same vehicle. Prior work re-ranks appearance
matches using time gaps and camera
distances~\cite{liu2016progressive}, adjusts matching scores with
travel-time distributions between camera
pairs~\cite{wang2017orientation}, and scores candidate paths through
intermediate observations~\cite{shen2017path}. In person Re-ID,
spatial-temporal patterns between cameras are estimated and fused with
visual similarity~\cite{wang2019streid,lv2018tfusion,ren2021instd}.
Tracking systems built for the AI City
Challenge~\cite{naphade2022aicity} use temporal constraints, entry and
exit zones, scene topology and camera link
models~\cite{wu2018spacetime,yang2022boxgrained,liu2021crossroad,hsu2021metadata,li2022aicmcvt,specker2022aicmcvt,tran2022aicmcvt},
and later methods learn to fuse transition-time distributions with
appearance~\cite{kim2024fusionnet,kim2023spatiotemporal} or predict
travel times from traffic conditions~\cite{tak2026visualtemporal}.
These approaches use
information about the target's own journey; we include a transit-time
score to measure what neighbors add beyond it.

\textbf{Neighbors as matching evidence.}
Objects that travel with a target can help to identify it. Group re-identification matches sets of people who move
together, using both group-level and member-level
correspondences~\cite{zheng2009groups,lin2021groupreid}. Later work
encodes groups with transferred sparse
features~\cite{lisanti2017group}, context graphs over the
members~\cite{yan2023macg} and the relative 3D layout of the
members~\cite{zhang2022layout}.
In person Re-ID, Cao et al.~\cite{cao2017cotravelers}
compare sets of people moving together and use the set distance to
weight individual matching scores, allowing group membership to change.
In person search, context graphs select surrounding people and combine
their appearance matches~\cite{yan2019contextgraph}, and group members
have been matched as nearest-neighbor graphs~\cite{zhu2021gcgnn}.

In traffic engineering, vehicles have long been re-identified between
freeway detectors by matching platoons instead of single
vehicles~\cite{coifman2002platoon}. Multi-camera vehicle tracking systems built for the AI City Challenge apply a
similar idea to nearby traffic when they associate tracklets across cameras.
Liu et al.~\cite{liu2022intervehicle} match nearby vehicles by appearance
using Hungarian assignment and combine their matched similarities with
the target similarity. Chung et al.~\cite{chung2022contextual} count
bipartite matches between the neighbors leaving with the earlier target and
those entering with the later one, and reduce the tracklet distance by a
fixed factor per match.

These two methods match neighbors with fixed rules, an assignment by
appearance or a count of matches, and use the result inside a larger
tracking pipeline. We instead learn the matching from appearance and
relative motion, let a neighbor remain unmatched, and measure what
neighbors add to retrieval under fixed queries and galleries, and when
they help.

\textbf{Datasets with surrounding traffic.}
VehicleID~\cite{liu2016vehicleid} supports appearance-based retrieval,
and VeRi-776~\cite{liu2016progressive} adds camera and time labels, but
their crop-based protocols do not retain neighboring tracklets. We therefore
build our evaluations from multi-camera traffic video with vehicle
annotations and camera calibration:
I24-3D~\cite{gloudemans2023i24}, CityFlow~\cite{tang2019cityflow} and
Synthehicle~\cite{herzog2023synthehicle} (\cref{sec:setup}).

%% file: sections/method.tex
\section{Method}
\label{sec:method}

\subsection{Problem Formulation and Overview}
\label{sec:setting}
\label{sec:formulation}

\begin{figure*}[!t]
\centering
\includegraphics[width=\textwidth]{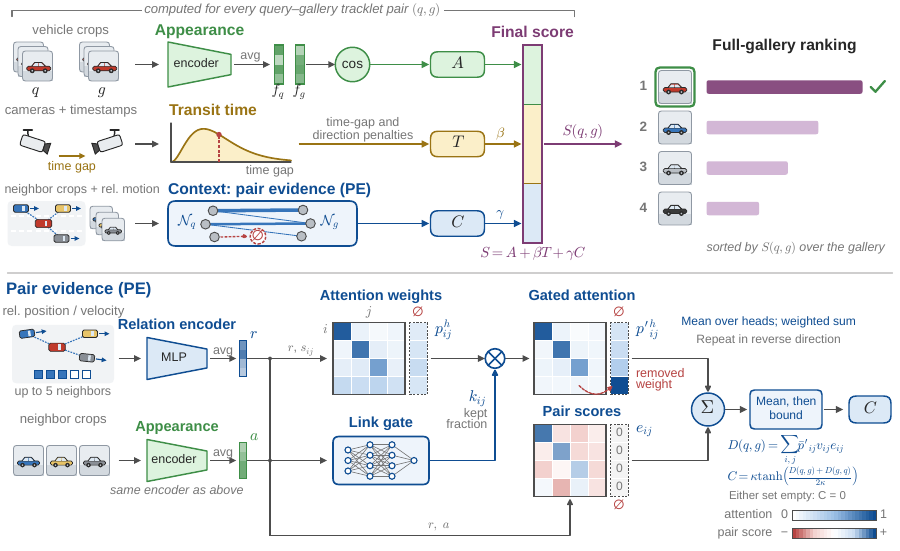}
\caption{\textbf{PEAT retrieval pipeline.} Appearance $A$, transit time $T$
and the context score $C$ rank the gallery via
$S=A+\beta T+\gamma C$. The lower diagram details PE: it assigns attention to neighbors and Null;
the link gate transfers rejected weight to Null. Weighted pair scores
are summed in both directions and bounded to give $C$
(\crefrange{eq:neighbor_logits}{eq:context_score}). One head is shown;
matrix values and rankings are illustrative.}
\label{fig:retrieval_pipeline}
\end{figure*}

Given a query tracklet $q$, our goal is to retrieve tracklets of the
same vehicle from other cameras. Each tracklet follows one vehicle, the
\emph{target}. The vehicles that travel near the target are its
\emph{neighbors}. PEAT scores each candidate tracklet $g$
in the gallery by combining target appearance $A$, transit
time $T$ and a context score $C$ computed from the neighbors
(\cref{fig:retrieval_pipeline}):
\begin{equation}
S(q,g)=A(q,g)+\beta\,T(q,g)+\gamma\,C(q,g).
\label{eq:fusion}
\end{equation}
$A$ compares the appearance of $q$ and $g$, and $T$ the time between
them (\cref{sec:appearance_physics}). $C$ compares their neighbors:
it is the output of \emph{pair evidence} (PE), our neighbor matcher
(\cref{sec:context,sec:link_gate}). The weights
$\beta$ and $\gamma$ control the contributions of $T$ and $C$ and are
selected on validation data (\cref{sec:training}). We omit the
weights when naming scores: $A{+}T$ denotes $A+\beta T$, and
$A{+}T{+}\mathrm{PE}$ denotes the full score $S$, that is, PEAT.

\subsection{Appearance and Transit Time}
\label{sec:appearance_physics}

\textbf{Target appearance.}
For each tracklet $o$, of a target or a neighbor, we average the
normalized features of the same appearance encoder over up to 16 crops
sampled evenly along its track and
normalize the average to unit length to obtain its appearance feature $f_o$.
Target appearance is the cosine similarity $A(q,g)=f_q^\top f_g$. For a
neighbor, we write the feature as $a$. PEAT is agnostic to the choice of appearance encoder;
\cref{tab:encoders} lists the twelve we evaluate.

\textbf{Transit time.}
The transit score penalizes a candidate when the time between the two
observations is unusual for their camera
pair~\cite{liu2016progressive,wang2017orientation}:
\begin{equation}
T(q,g)=-\min\{1,\ u(\tau)+0.5\,m_{qg}\}.
\label{eq:transit_body}
\end{equation}
Here $\tau$ is the time gap between the two tracklets, $u(\tau)\in[0,1]$
is a time penalty that grows as the gap becomes rarer, and $m_{qg}=1$ if
their travel directions are known and differ; $T=0$ means no penalty. We
measure $\tau$ from the end of the earlier tracklet to the start of the
later one, so tracklets that overlap in time have a negative gap. We
estimate the usual gaps from the evaluated video itself, without identity
labels. Two tracklets in different cameras of the same scene that are each
other's best appearance match are likely the same vehicle, so we collect
the gaps of such pairs for each ordered camera pair. We fit a Gaussian
kernel density estimate (KDE) $\hat f$ to these
gaps~\cite{silverman1986density,wang2019streid} and set
$u(\tau)=\min\{1,\,\log(\hat f_{\max}/\hat f(\tau))/\log 100\}$: the most
common gap gets no penalty, and a gap 100 times less likely gets the full
penalty. As an alternative that validation can select, $u$ is zero inside
the range between the 5th and 95th percentiles of the gaps, widened by
3\,s on each side, and grows linearly to one at 5\,s outside it. Where
fewer than ten samples are available, $u=0$.

\subsection{Pair Evidence (PE)}
\label{sec:readouts}
\label{sec:context}
Pair evidence (PE) is our whole neighbor matcher: it compares the neighbors
of $q$ with those of $g$ and returns the context score $C(q,g)$. Its parts have
distinct roles. Attention and the link gate estimate which neighbors may
correspond. The pair score $e_{ij}$ is signed evidence for or against the
match between $q$ and $g$. $C(q,g)$ aggregates the pair scores and is
added to the retrieval score.

\textbf{Neighbor selection.}
For each target, we consider the vehicles that appear in the same camera
at the same time and travel in the same direction. We rank them by their
average distance to the target on the ground plane, over the frames they
share, and keep up to five of the nearest vehicles. These are the
target's neighbors.

\textbf{Relative position and velocity.}
Each vehicle has a position on the ground plane. I24-3D and Synthehicle
provide it; on CityFlow, we project the bottom center of each annotated
box with the camera calibration. For each target and each of its
neighbors, we sample the relative position $\delta p$ and the relative
velocity $\delta v$ of the neighbor at up to 16 times when both are
visible. On I24-3D and CityFlow, both are expressed along and across the
road in each camera, with the along-road axis pointing in the target's
direction of travel; on Synthehicle, in the target's heading frame at each
sampled time. We use only these relative values, measured within one
camera, and never compare absolute positions across cameras. The
neighbors of the query and of the candidate need not be observed at the
same time.

A shared multilayer perceptron (MLP) encodes each sample: its four values
and a flag that marks whether the velocity is available. A missing
velocity is set to zero. We skip samples without a valid position and
drop a neighbor that has no valid sample. We then average the encoded
samples of a neighbor into a 64-dimensional relation feature: $r_{qi}$
for neighbor $i$ of the query and $r_{gj}$ for neighbor $j$ of the
candidate. The average ignores the order of the
samples~\cite{zaheer2017deepsets}.

\textbf{Matching the two neighbor sets.}
We do not know which neighbor of the query is the same vehicle as which
neighbor of the candidate, and a neighbor of one may have no counterpart
among the neighbors of the other. We therefore compute a soft matching
between the two neighbor sets, as learned matchers do for image
keypoints~\cite{sarlin2020superglue,lindenberger2023lightglue}. In each
attention head~\cite{vaswani2017attention}, every neighbor of
the query distributes a total weight of one over the neighbors of the
candidate and an extra option, Null~\cite{sarlin2020superglue}, which
receives the weight of a neighbor that has no counterpart.

For neighbor $i$ of the query and neighbor $j$ of the candidate, let
$s_{ij}=a_{qi}^{\top}a_{gj}$ be their appearance similarity, set to zero
if either feature is unavailable. Let $\mathcal N_g$ be the set of the
candidate's neighbors. We use $H=4$ attention heads, and each head $h$ computes
\begin{equation}
\begin{gathered}
\ell^{h}_{ij}=\frac{(W^h_Qr_{qi})^\top(W^h_Kr_{gj})}{\sqrt{d}}
             +\eta\,s_{ij},\\
p^h_{ij}=\frac{\exp(\ell^h_{ij})}
{\exp(\ell^h_{i\varnothing})+\sum_{k\in\mathcal N_g}\exp(\ell^h_{ik})}.
\end{gathered}
\label{eq:neighbor_logits}
\end{equation}
Here $p^h_{ij}$ is the weight that neighbor $i$ of the query places on
neighbor $j$ of the candidate in head $h$, and $p^h_{i\varnothing}$ is its
weight on Null. $W^h_Q$ and $W^h_K$ are learned projections to
$d=64/H=16$ dimensions, $\eta$ is a learned scalar, and the Null logit
$\ell^h_{i\varnothing}$ uses a learned key. Unlike a one-to-one
assignment, several neighbors of the query can place weight on the same
neighbor of the candidate.

\textbf{Pair scores.}
A separate MLP computes the pair score for every pair of neighbors, Null
excluded:
\begin{equation}
\begin{aligned}
e_{ij}=\operatorname{MLP}\bigl(&[\,|r_{qi}-r_{gj}|,\ r_{qi}\odot r_{gj},\\
&s_{ij},\ \Delta^{\mathrm{row}}_{ij},\ \Delta^{\mathrm{col}}_{ij}\,]\bigr).
\end{aligned}
\label{eq:pair_evidence}
\end{equation}
The first two inputs compare the relation features of the two neighbors;
$\odot$ denotes elementwise multiplication. The last two inputs are
appearance margins. $\Delta^{\mathrm{row}}_{ij}$ is $s_{ij}$ minus the mean
appearance similarity between neighbor $i$ of the query and the other
valid neighbors of the candidate. $\Delta^{\mathrm{col}}_{ij}$ is $s_{ij}$
minus the mean similarity between neighbor $j$ of the candidate and the
other valid neighbors of the query. A neighbor is valid if it has an
appearance feature, and each margin is zero when there is no other valid
neighbor. The margins show whether the pair stands out among competing
pairs. A positive $e_{ij}$ supports the match between $q$ and $g$, and a
negative $e_{ij}$ counts against it. The pair-score MLP is trained through the
target-match loss on $C$. Neighbor identities supervise attention through a
separate correspondence loss (\cref{sec:training}).

\subsection{Link Gate and Context Score}
\label{sec:link_gate}
Attention can still place weight on two neighbors that are different
vehicles. The link gate checks each pair directly. Its MLP takes the
relation features, the appearance similarity and the appearance margins
of the pair, with flags for missing features, and outputs a confidence
$c_{ij}\in(0,1)$ that neighbors $i$ and $j$ are the same vehicle. We train the gate with the identity
labels of the neighbors, while the appearance encoder and the rest of PE
stay frozen (\cref{sec:training}). The confidence decides how much
attention weight stays on the pair:
\begin{equation}
\begin{gathered}
k_{ij}=1-t(1-c_{ij}),\qquad p'^{\,h}_{ij}=k_{ij}p^h_{ij},\\
p'^{\,h}_{i\varnothing}=p^h_{i\varnothing}
  +\textstyle\sum_j(1-k_{ij})p^h_{ij}.
\end{gathered}
\label{eq:link_gate}
\end{equation}
Here $k_{ij}$ is the fraction of the weight that stays. The strength
$t\in[0,1]$ is selected on validation data and then fixed; with $t=0$,
the attention is unchanged. The weight removed from a pair moves to Null
and is not given to other neighbors.

The context score sums the pair scores, weighted by the gated attention.
We first average the gated weights over the four heads,
$\bar p'_{ij}=\frac14\sum_h p'^{\,h}_{ij}$. We then weight each pair score
by $\bar p'_{ij}$ and sum over all pairs, which gives $D(q,g)$. We repeat
the computation with the roles of the query and the candidate exchanged,
using the same parameters, and combine the two directions:
\begin{equation}
\begin{gathered}
D(q,g)=\textstyle\sum_{i,j}\bar p'_{ij}\,v_{ij}\,e_{ij},\\
C(q,g)=\kappa\tanh\!\Big(\frac{D(q,g)+D(g,q)}{2\kappa}\Big).
\end{gathered}
\label{eq:context_score}
\end{equation}
Here $v_{ij}=1$ if both neighbors are valid and $v_{ij}=0$ otherwise, so
a pair without appearance features can receive attention but adds no
evidence. Weight on Null adds none either. We sum over the pairs and do
not average, so that evidence from several neighbors adds up and negative
pair scores lower the total. The function $\kappa\tanh$ keeps $C$ within
$[-\kappa,\kappa]$, and we set $\kappa=2$ on all datasets. If the query or
the candidate has no neighbor, $C(q,g)=0$, and the candidate is ranked by
$A{+}T$ alone.

\subsection{Training and Inference}
\label{sec:training}
\textbf{Training.}
We train the models of each dataset on its training vehicles
(\cref{tab:data_splits}), in three stages. Each stage trains one part
and keeps the others frozen, so that the appearance encoder can be
replaced and the gate can be switched off without changing the rest.

\emph{Stage 1, appearance.} We fine-tune the appearance encoder with
identity cross-entropy and batch-hard triplet
loss~\cite{hermans2017triplet}.

\emph{Stage 2, context.} We train the relation encoder, the attention and
the pair-score MLP, with the gate switched off ($t=0$). The training data
are pairs of tracklets $(q,g)$, with label $y_{qg}=1$ if the two show the
same vehicle and $y_{qg}=0$ otherwise. The loss is
\begin{equation}
\mathcal L_{\mathrm{context}}=
\operatorname{WBCE}(4C,y_{qg})+0.1\,\mathcal L_{\mathrm{corr}}.
\end{equation}
The first term is a weighted binary cross-entropy (WBCE) that takes
$4C(q,g)$ as the logit of a match. The second term supervises the attention on the
pairs with $y_{qg}=1$: each neighbor should place its weight on the
neighbor with the same identity, or on Null if there is none.

\emph{Stage 3, gate.} We train only the gate, with a balanced binary
cross-entropy on labels $z_{ij}$ that are one if neighbors $i$ and $j$ are
the same vehicle. These labels come from both matching and non-matching
pairs $(q,g)$.

We train stages 2 and 3 for 20 epochs each and use the model from the
final epoch.

\textbf{Validation and inference.}
We select every setting on validation data, in three steps. First, we
keep the appearance checkpoint with the highest validation mAP. Second,
we select the transit variant and $\beta$ by the validation mAP of
$A{+}T$. Third, with these fixed, we select $\gamma$ and $t$ jointly by
the validation mAP of the full score, averaged over the three seeds. The
same rule and the same search grids are used for every dataset and every
appearance encoder. All weights and
settings are then frozen. At inference, only the transit model uses the
evaluated video: it is estimated from the unlabeled tracklets of that
video (\cref{sec:appearance_physics}), without gradient updates or
identity labels.

%% file: sections/experimental_setup.tex
\section{Experimental Setup}
\label{sec:setup}
\label{sec:datasets}
\label{sec:dataset_selection}
\label{sec:evaluation_protocol}

\input{tables/data_splits_v3}
\textbf{Datasets.}
We evaluate on three multi-camera vehicle datasets
(\cref{tab:data_splits}). I24-3D~\cite{gloudemans2023i24} records a
highway; we train and validate on Scene3 and evaluate on Scene1 and
Scene2. Synthehicle~\cite{herzog2023synthehicle} is generated with the
CARLA simulator~\cite{dosovitskiy2017carla} and uses different towns for
training (Town01--04), validation (Town05) and evaluation (Town06, 07 and
10HD). CityFlow~\cite{tang2019cityflow} records an urban road network.
Its official test scenario has no public annotations, so we use S05, the
annotated scenario with the most vehicles, and split its vehicles into
training, validation and evaluation sets. Unlike the other two datasets,
CityFlow therefore tests new vehicles in the same 19 cameras, and this
split is not an official benchmark protocol. No vehicle used for
evaluation appears in training or validation. The split also applies to
neighbors: a training target uses only training vehicles as neighbors,
and a validation or evaluation target uses training vehicles and those of
its own split. No identity label of a validation or evaluation vehicle is
therefore used in training. At evaluation, identity labels are used only to compute mAP and
never enter the scores.

\textbf{Evaluation protocol.}
\label{sec:uncal}
All experiments use the ground-truth tracks and vehicle positions of each
dataset, so the results measure re-identification itself and not tracking
errors. A query is a tracklet with at least one true match in another
camera. Its gallery contains every tracklet of the same set except those
from the query's own camera. We report retrieval mAP (\%). PE is trained three times
with different random seeds, and every result that uses PE is the mean
over the three models. On Synthehicle, we compute mAP for each scene
and average over the scenes; on the other sets, we average over all
queries.

\textbf{Baselines.}
We compare with twelve appearance encoders (\cref{tab:encoders}).
Each one ranks the gallery by the appearance of the target vehicle alone.
We fine-tune every encoder on the training vehicles of each dataset. PEAT then adds transit time and PE to the same encoder, so any gain
over that encoder comes from the added terms. All weights and settings
are selected on validation data and fixed before evaluation. For the detailed analyses
(\crefrange{sec:robustness}{sec:ablation}), we use FastReID as
the \emph{base appearance encoder}. Its code and weights are public, and it is neither the weakest nor the strongest of the twelve encoders
on any evaluation set.

\textbf{Implementation details.}
All stages use AdamW, with learning rates of $3.5\times10^{-5}$ in
stage~1 (lower for CLIP-ReID, PCL-CLIP, PBR-ReID and VehicleNet),
$10^{-4}$ in stage~2 and $10^{-3}$ in stage~3. We train on NVIDIA H100
and A30 GPUs.

%% file: tables/data_splits_v3.tex
\begin{table}[t]
\centering
\caption{\textbf{The four evaluation sets} (ground-truth tracks). Vehicles: vehicles used for training / validation / evaluation; I24-3D Scene1 and Scene2 use models trained and validated on Scene3. Cams: cameras (per scene for Synthehicle). Shared neighbors: mean number of vehicles that are neighbors of both a query and its true match.}
\label{tab:data_splits}
\footnotesize
\setlength{\tabcolsep}{4pt}
\resizebox{\columnwidth}{!}{%
\begin{tabular}{@{}llcrrc@{}}
\toprule
Set & Setting & Cams & \shortstack{Vehicles\\(train / val / eval)} & Queries & \shortstack{Shared\\neighbors} \\
\midrule
I24-3D Scene1 & Highway & 17 & 241 / 40 / 317 & 4,189 & 3.44 \\
I24-3D Scene2 & Highway & 17 & 241 / 40 / 92 & 824 & 2.78 \\
CityFlow & Urban & 19 & 233 / 52 / 52 & 427 & 0.52 \\
Synthehicle & Synthetic & 3--7 & 2,827 / 704 / 1,382 & 5,924 & 1.68 \\
\bottomrule
\end{tabular}}
\end{table}

%% file: sections/results.tex
\section{Experimental Results}
\label{sec:results_collection}

\subsection{Main Benchmark}
\label{sec:main_result}

\input{tables/encoders_main}
\input{figures/lookalike}
\input{figures/removal_rate}
\textbf{PEAT improves every appearance encoder.}
\Cref{tab:encoders} reports the mAP of each of the twelve encoders:
alone ($A$), with transit time ($+T$), and with PEAT. PEAT raises mAP for every encoder on every
evaluation set. Averaged over the encoders, mAP rises from 58.28 to 91.56
on I24-3D Scene1, from 22.08 to 52.10 on Scene2, and from 49.87 to 71.87
on Synthehicle. Even the strongest encoder, PBR-ReID, improves from 80.36 to 96.15 on
Scene1. On CityFlow the gain is smaller, 2.8 points on average, but every
encoder still improves.

\textbf{Neighbors add evidence beyond appearance and transit time.}
Does the gain come from neighbors or from transit time? The $+T$ column of \cref{tab:encoders} separates the two. Averaged over the encoders, transit time adds 15.6 and 5.7 points on the two I24-3D scenes, 1.1 points on CityFlow and 0.0 on Synthehicle. With FastReID, for example, no camera pair of CityFlow reaches ten gap samples, and only 0.1\% of the query--candidate pairs on Synthehicle receive a time penalty. Adding PE to $A{+}T$ then adds 17.7 and 24.3 points on the I24-3D scenes and 22.0 points on Synthehicle. Neighbors add more than transit time on every set, although on CityFlow neither adds much (1.7 points from PE); \cref{sec:causal} examines why. From here on, we measure the gain from neighbors against $A{+}T$.

\subsection{Robustness in Difficult Traffic Scenarios}
\label{sec:robustness}
Re-identification is hardest where many vehicles look alike, and
neighbors can be missing. We test both conditions.

\textbf{Neighbors help where appearance cannot tell vehicles apart.}
Some vehicles look at least as similar to a query as its true matches do on average. We call them look-alikes, and \cref{fig:lookalike} groups queries by how many they have. Appearance alone degrades steadily as look-alikes multiply. Transit time restores part of this loss on I24-3D and none on CityFlow and Synthehicle. Neighbors restore far more on I24-3D and Synthehicle. On I24-3D, the more look-alikes a query has, the more they restore; on Synthehicle, they help wherever a query has any look-alike. Without look-alikes, appearance alone already reaches 86 to 93 mAP, and neighbors add the least. The gain therefore concentrates on the queries that appearance and transit time leave ambiguous.

\textbf{Neighbors still help when many are missing.}
In practice, some neighbors go undetected, for example under occlusion. To test how our method behaves with fewer neighbors, we remove 25\%, 50\% or 75\% of the neighbors at random, without retraining or changing any setting (\cref{fig:removal_rate}). The gain over $A{+}T$ shrinks steadily as more neighbors are removed, with no sudden drop. Most of it remains with 25\% of the neighbors removed, and a gain of 1.4 to 2.4 points remains on I24-3D and Synthehicle even with 75\% removed.

\subsection{When Surrounding Traffic Helps}
\label{sec:causal}
\input{tables/timegap}
\input{figures/shared_neighbors}
The gain from neighbors is large on I24-3D and Synthehicle and small on CityFlow, and it shrinks as neighbors are removed (\cref{fig:removal_rate}). We now ask when neighbors help.

\textbf{Neighbors help most between nearby observations.}
A query and its true match can be seconds apart or more than a minute apart. \Cref{tab:timegap} groups positive pairs, each a query and one of its true matches, by this time gap. For each group, it reports how many neighbors the two share and how much PE raises the rate at which the true match ranks above every false candidate. For matches less than 10\,s away, PE raises this rate sharply on I24-3D and Synthehicle. The gain then shrinks with every step in the time gap, and on Synthehicle it is nearly gone beyond 60\,s. The I24-3D recordings are short and have few pairs beyond 30\,s, but the gain already narrows at 10--30\,s. The number of shared neighbors falls along the same path. On CityFlow, PE helps only below 10\,s. The gain thus follows the neighbors that two observations share.

\textbf{The gain grows with the number of shared neighbors.}
Neighbors can identify a vehicle only if they travel with it and not with others. They do: a false candidate shares a neighbor with the query in only 1\% to 11\% of cases, and look-alikes hardly more often than other vehicles. What varies is how many neighbors the true matches share. \Cref{fig:shared} groups positive pairs by this number. When the two share no neighbor, PE does not help and can cost a little ($-$4.4 to $+$1.6 points). On I24-3D and Synthehicle, the gain then grows with each shared neighbor; with three or more on Scene1, PEAT ranks the true match above every false candidate for 82.2\% of pairs, against 49.4\% for $A{+}T$. Limited neighbor sharing is consistent with the smaller CityFlow gains: its pairs with two shared neighbors gain as well, but 89\% of its pairs share one neighbor or none. The same holds with the strongest encoder, PBR-ReID: neighbors again add more than transit time, help most for queries with look-alikes, and help more as a query and its true match share more neighbors. These results are provided in the supplementary material.

\subsection{Ablation Studies}
\label{sec:ablation}
\input{tables/ablation}

\Cref{tab:ablation} shows what each part of PEAT contributes. Each row removes or limits one part and leaves the rest unchanged.

\textbf{Neighbor appearance and relative motion are both needed.}
PE compares neighbors by how they move relative to the target and by how they look. The two variants set the removed input to zero, in training and at evaluation, and keep the validity flags of the neighbors. Without neighbor appearance, $s_{ij}$ and the margins are therefore zero in the attention, the pair-score MLP and the link gate, while $v_{ij}$ is unchanged. Which of the two matters more depends on the dataset. On I24-3D, relative motion carries most of the gain: without it, mAP falls back close to $A{+}T$ (\cref{tab:encoders}), while removing neighbor appearance costs only 4 to 5 points. On Synthehicle the order is reversed. On both datasets, the full model is better than either variant.

\textbf{Pair scores and the link gate both contribute.}
Without pair scores, the context score only counts how much attention falls on the neighbors of the candidate. mAP then drops by 6.6 points on Scene1, 13.8 on Scene2 and 9.0 on Synthehicle. Without the gate, it drops by about 3 points on the same sets.

\textbf{More neighbors help, and the first few help the most.}
The last rows keep only the nearest one to four neighbors of each tracklet at inference; the full model keeps five. On I24-3D and Synthehicle, mAP rises with each neighbor that is kept. The first two or three add the most; the fourth and the fifth add about 1 to 2 points. On CityFlow, no variant differs from the full model by more than 0.5 points (\cref{sec:causal}).

%% file: tables/encoders_main.tex
\begin{table*}[t]
\centering
\caption{\textbf{PEAT improves every appearance encoder} (mAP, \%). $A$: the encoder ranks candidates by target appearance only. $+T$: the same encoder with transit time. $+$PEAT: the same encoder with PEAT; the small number is the gain over $A$ in mAP points. Every encoder is fine-tuned on the training vehicles of each dataset. Bold: best in each column; underlined: second best. $^\dagger$VehicleNet is pretrained on data that include CityFlow. PVEN: global feature. $^\ddagger$Pretrained by us on VeRi-776 with the official code.}
\label{tab:encoders}
\footnotesize
\setlength{\tabcolsep}{2.6pt}
\definecolor{oursbg}{rgb}{0.87,0.93,0.99}
\definecolor{gaincol}{rgb}{0.04,0.24,0.48}
\begin{tabular}{@{}l ccl ccl ccl ccl@{}}
\toprule
 & \multicolumn{3}{c}{I24-3D Scene1} & \multicolumn{3}{c}{I24-3D Scene2} & \multicolumn{3}{c}{CityFlow} & \multicolumn{3}{c}{Synthehicle} \\
\cmidrule(lr){2-4}\cmidrule(lr){5-7}\cmidrule(lr){8-10}\cmidrule(l){11-13}
Method & $A$ & $+T$ & \cellcolor{oursbg}$+$PEAT & $A$ & $+T$ & \cellcolor{oursbg}$+$PEAT & $A$ & $+T$ & \cellcolor{oursbg}$+$PEAT & $A$ & $+T$ & \cellcolor{oursbg}$+$PEAT \\
\midrule
PAMTRI~\cite{tang2019pamtri} & 45.59 & 67.67 & \cellcolor{oursbg}87.84\,{\scriptsize\color{gaincol}$+$42.3} & 14.52 & 20.18 & \cellcolor{oursbg}46.61\,{\scriptsize\color{gaincol}$+$32.1} & 63.64 & 66.36 & \cellcolor{oursbg}67.63\,{\scriptsize\color{gaincol}$+$4.0} & 48.02 & 48.03 & \cellcolor{oursbg}69.14\,{\scriptsize\color{gaincol}$+$21.1} \\
PVEN~\cite{meng2020pven} & 51.25 & 70.10 & \cellcolor{oursbg}92.03\,{\scriptsize\color{gaincol}$+$40.8} & 13.54 & 19.24 & \cellcolor{oursbg}43.66\,{\scriptsize\color{gaincol}$+$30.1} & 64.56 & 66.81 & \cellcolor{oursbg}67.39\,{\scriptsize\color{gaincol}$+$2.8} & 48.62 & 48.62 & \cellcolor{oursbg}69.96\,{\scriptsize\color{gaincol}$+$21.3} \\
TransReID~\cite{he2021transreid} & 61.72 & 75.90 & \cellcolor{oursbg}89.74\,{\scriptsize\color{gaincol}$+$28.0} & 28.43 & 34.89 & \cellcolor{oursbg}51.05\,{\scriptsize\color{gaincol}$+$22.6} & 80.71 & 80.73 & \cellcolor{oursbg}83.71\,{\scriptsize\color{gaincol}$+$3.0} & \underline{52.91} & \underline{52.91} & \cellcolor{oursbg}\underline{74.03}\,{\scriptsize\color{gaincol}$+$21.1} \\
HRCN~\cite{zhao2021hrcn} & 53.06 & 70.21 & \cellcolor{oursbg}91.10\,{\scriptsize\color{gaincol}$+$38.0} & 25.96 & 32.79 & \cellcolor{oursbg}\underline{59.91}\,{\scriptsize\color{gaincol}$+$33.9} & 70.90 & 71.37 & \cellcolor{oursbg}72.73\,{\scriptsize\color{gaincol}$+$1.8} & 50.49 & 50.55 & \cellcolor{oursbg}72.68\,{\scriptsize\color{gaincol}$+$22.2} \\
VehicleNet~\cite{zheng2021vehiclenet}$^\dagger$ & 55.70 & 72.17 & \cellcolor{oursbg}91.97\,{\scriptsize\color{gaincol}$+$36.3} & 12.03 & 18.31 & \cellcolor{oursbg}46.55\,{\scriptsize\color{gaincol}$+$34.5} & 79.49 & 80.97 & \cellcolor{oursbg}83.11\,{\scriptsize\color{gaincol}$+$3.6} & 44.86 & 44.88 & \cellcolor{oursbg}68.44\,{\scriptsize\color{gaincol}$+$23.6} \\
UFDN~\cite{qian2022ufdn} & 32.33 & 56.41 & \cellcolor{oursbg}83.37\,{\scriptsize\color{gaincol}$+$51.0} & 5.46 & 9.36 & \cellcolor{oursbg}34.92\,{\scriptsize\color{gaincol}$+$29.5} & 68.83 & 68.87 & \cellcolor{oursbg}71.53\,{\scriptsize\color{gaincol}$+$2.7} & 46.45 & 46.42 & \cellcolor{oursbg}69.28\,{\scriptsize\color{gaincol}$+$22.8} \\
FastReID~\cite{he2020fastreid} & 52.63 & 69.59 & \cellcolor{oursbg}90.70\,{\scriptsize\color{gaincol}$+$38.1} & \underline{29.13} & \underline{35.18} & \cellcolor{oursbg}\textbf{64.05}\,{\scriptsize\color{gaincol}$+$34.9} & 67.26 & 67.79 & \cellcolor{oursbg}68.68\,{\scriptsize\color{gaincol}$+$1.4} & 48.88 & 48.94 & \cellcolor{oursbg}70.91\,{\scriptsize\color{gaincol}$+$22.0} \\
CLIP-ReID~\cite{li2023clipreid} & \underline{72.99} & \underline{82.99} & \cellcolor{oursbg}\underline{95.34}\,{\scriptsize\color{gaincol}$+$22.3} & 24.18 & 30.53 & \cellcolor{oursbg}54.94\,{\scriptsize\color{gaincol}$+$30.8} & \underline{82.27} & \underline{83.65} & \cellcolor{oursbg}\underline{85.45}\,{\scriptsize\color{gaincol}$+$3.2} & 52.11 & 52.11 & \cellcolor{oursbg}73.52\,{\scriptsize\color{gaincol}$+$21.4} \\
AdaSP~\cite{zhou2023adasp}$^\ddagger$ & 60.75 & 76.20 & \cellcolor{oursbg}92.48\,{\scriptsize\color{gaincol}$+$31.7} & 27.12 & 32.95 & \cellcolor{oursbg}55.33\,{\scriptsize\color{gaincol}$+$28.2} & 71.71 & 74.22 & \cellcolor{oursbg}75.07\,{\scriptsize\color{gaincol}$+$3.4} & 51.14 & 51.10 & \cellcolor{oursbg}72.07\,{\scriptsize\color{gaincol}$+$20.9} \\
MBR4B~\cite{almeida2023mbr}$^\ddagger$ & 65.48 & 79.79 & \cellcolor{oursbg}94.39\,{\scriptsize\color{gaincol}$+$28.9} & 27.86 & 34.71 & \cellcolor{oursbg}58.04\,{\scriptsize\color{gaincol}$+$30.2} & 80.00 & 80.79 & \cellcolor{oursbg}82.93\,{\scriptsize\color{gaincol}$+$2.9} & 48.16 & 48.16 & \cellcolor{oursbg}73.48\,{\scriptsize\color{gaincol}$+$25.3} \\
PCL-CLIP~\cite{li2023pclclip}$^\ddagger$ & 67.46 & 78.80 & \cellcolor{oursbg}93.63\,{\scriptsize\color{gaincol}$+$26.2} & 22.29 & 26.78 & \cellcolor{oursbg}53.28\,{\scriptsize\color{gaincol}$+$31.0} & 82.21 & 83.02 & \cellcolor{oursbg}84.99\,{\scriptsize\color{gaincol}$+$2.8} & 51.43 & 51.48 & \cellcolor{oursbg}72.93\,{\scriptsize\color{gaincol}$+$21.5} \\
PBR-ReID~\cite{psalta2026pbr}$^\ddagger$ & \textbf{80.36} & \textbf{86.23} & \cellcolor{oursbg}\textbf{96.15}\,{\scriptsize\color{gaincol}$+$15.8} & \textbf{34.43} & \textbf{38.70} & \cellcolor{oursbg}56.91\,{\scriptsize\color{gaincol}$+$22.5} & \textbf{91.29} & \textbf{91.65} & \cellcolor{oursbg}\textbf{92.90}\,{\scriptsize\color{gaincol}$+$1.6} & \textbf{55.40} & \textbf{55.41} & \cellcolor{oursbg}\textbf{76.01}\,{\scriptsize\color{gaincol}$+$20.6} \\
\midrule
Mean of the twelve & 58.28 & 73.84 & \cellcolor{oursbg}91.56\,{\scriptsize\color{gaincol}$+$33.3} & 22.08 & 27.80 & \cellcolor{oursbg}52.10\,{\scriptsize\color{gaincol}$+$30.0} & 75.24 & 76.35 & \cellcolor{oursbg}78.01\,{\scriptsize\color{gaincol}$+$2.8} & 49.87 & 49.88 & \cellcolor{oursbg}71.87\,{\scriptsize\color{gaincol}$+$22.0} \\
\bottomrule
\end{tabular}
\end{table*}

%% file: figures/lookalike.tex
\begin{figure*}[!t]
\centering
\includegraphics[width=\textwidth]{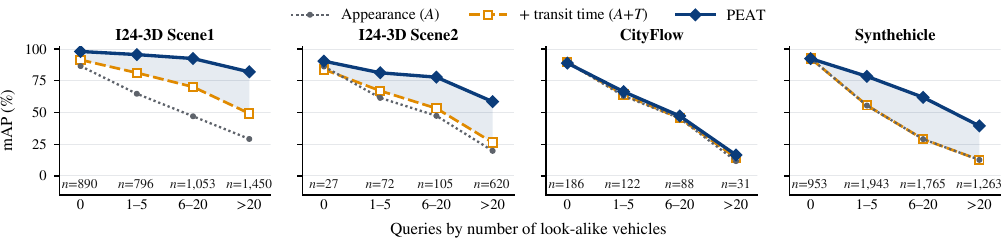}
\caption{\textbf{Neighbors help where appearance cannot tell vehicles
apart} (mAP, \%). A look-alike is another
vehicle that looks at least as similar to the query as its true matches
do on average. The $x$-axis groups the queries by their number of
look-alikes; $n$ is the number of queries in a group, and the $y$-axis is
their mAP. Shading: gain from neighbors.}
\label{fig:lookalike}
\end{figure*}

%% file: figures/removal_rate.tex
\begin{figure}[!t]
\centering
\includegraphics[width=0.864\linewidth]{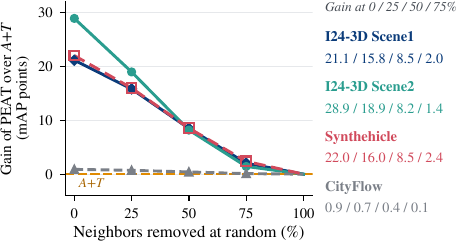}
\caption{\textbf{Neighbors still help when many are missing.}
Each neighbor of every tracklet is removed at random with the given
probability, without retraining or changing any setting. With no neighbors, the
ranking equals $A{+}T$.}
\label{fig:removal_rate}
\end{figure}

%% file: tables/timegap.tex
\begin{table}[t]
\centering
\caption{\textbf{Neighbors help most between nearby observations.} Each row groups pairs of a query and one of its true matches by the time between the two. Shared: average number of neighbors that the two have in common. Gain: how much PE raises the percentage of pairs in which the true match ranks above every false candidate. --: no pairs. Scene1 at 10--30\,s and Scene2 at 30--60\,s hold only 3\% and 2\% of the pairs.}
\label{tab:timegap}
\footnotesize
\setlength{\tabcolsep}{2pt}
\begin{tabular}{@{}l cc cc cc cc@{}}
\toprule
 & \multicolumn{4}{c}{I24-3D} & & & & \\
\cmidrule(lr){2-5}
 & \multicolumn{2}{c}{Scene1} & \multicolumn{2}{c}{Scene2} & \multicolumn{2}{c}{CityFlow} & \multicolumn{2}{c}{Synthehicle} \\
\cmidrule(lr){2-3}\cmidrule(lr){4-5}\cmidrule(lr){6-7}\cmidrule(l){8-9}
Time gap & {\scriptsize Shared} & {\scriptsize Gain} & {\scriptsize Shared} & {\scriptsize Gain} & {\scriptsize Shared} & {\scriptsize Gain} & {\scriptsize Shared} & {\scriptsize Gain} \\
\midrule
$<$10\,s & 3.48 & $+$29.4 & 3.07 & $+$28.1 & 0.75 & $+$3.9 & 2.40 & $+$52.2 \\
10--30\,s & 2.30 & $+$15.8 & 2.16 & $+$7.7 & 0.62 & $-$1.6 & 1.13 & $+$16.8 \\
30--60\,s & -- & -- & 1.87 & 0.0 & 0.42 & 0.0 & 0.78 & $+$9.3 \\
$>$60\,s & -- & -- & -- & -- & 0.26 & $-$1.1 & 0.47 & $+$1.0 \\
\bottomrule
\end{tabular}
\end{table}

%% file: figures/shared_neighbors.tex
\begin{figure*}[!t]
\centering
\includegraphics[width=\textwidth]{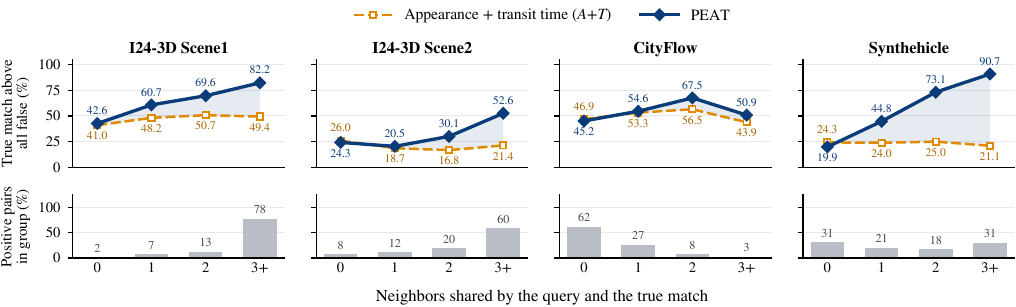}
\caption{\textbf{The gain grows with the number of shared neighbors.}
Positive pairs (a query and a true match) are grouped by the number of neighbors that the two share. Top: percentage of
pairs whose true match ranks above every false candidate. Bottom:
percentage of each set's pairs in each group. The last CityFlow group has
only 114 pairs, so its value is uncertain. Shading: gain from neighbors.}
\label{fig:shared}
\end{figure*}

%% file: tables/ablation.tex
\begin{table}[t]
\centering
\caption{\textbf{What each part of PEAT contributes} (mAP, \%; FastReID). Each row removes one part of PEAT or keeps fewer neighbors; the last row is the full model. Variants in the first three rows are retrained; the others change only inference. Results for more variants are provided in the supplementary material.}
\label{tab:ablation}
\footnotesize
\setlength{\tabcolsep}{1.5pt}
\definecolor{oursbg}{rgb}{0.87,0.93,0.99}
\begin{tabular}{@{}lcccc@{}}
\toprule
 & \multicolumn{2}{c}{I24-3D} & & \\
\cmidrule(lr){2-3}
Variant & Scene1 & Scene2 & CityFlow & Synthehicle \\
\midrule
\multicolumn{5}{l}{\emph{Neighbor inputs}} \\
\hspace{0.5em}w/o relative motion & 73.85 & 36.51 & 68.58 & 65.64 \\
\hspace{0.5em}w/o neighbor appearance & 85.96 & 59.76 & 68.51 & 57.87 \\
\midrule
\multicolumn{5}{l}{\emph{Matcher}} \\
\hspace{0.5em}w/o pair score & 84.08 & 50.29 & 68.68 & 61.93 \\
\hspace{0.5em}w/o link gate & 87.38 & 60.78 & 68.52 & 68.00 \\
\midrule
\multicolumn{5}{l}{\emph{Neighbors kept}} \\
\hspace{0.5em}nearest 1 & 73.61 & 42.33 & 68.59 & 58.38 \\
\hspace{0.5em}nearest 2 & 83.88 & 56.22 & 69.00 & 66.23 \\
\hspace{0.5em}nearest 3 & 87.19 & 61.52 & 69.05 & 68.94 \\
\hspace{0.5em}nearest 4 & 89.60 & 62.51 & 68.82 & 70.07 \\
\hspace{0.5em}nearest 5 (Ours) & 90.70 & 64.05 & 68.68 & 70.91 \\
\bottomrule
\end{tabular}
\end{table}

%% file: sections/conclusion.tex
\section{Conclusion}
Vehicles that look alike are hard to tell apart by appearance alone. We
asked how much the traffic around a vehicle helps to identify it, and
when. We introduced PEAT, a framework that adds transit time and pair
evidence (PE) to an appearance encoder. PE, its neighbor matcher,
compares the neighbors of a query and of a candidate by their appearance
and relative motion. With PEAT, retrieval mAP rose for all twelve vehicle
Re-ID encoders on every evaluation set. Neighbors help most
for queries with look-alikes, and the gain grows with the number of
neighbors that a query and its true match share. Neighbor appearance and
relative motion are both needed: relative motion matters more on I24-3D,
and neighbor appearance on Synthehicle. Surrounding traffic is thus a useful source of evidence for vehicle
Re-ID, beyond the crop of the target. Its value depends on how many
neighbors two observations share: where they share few, as on CityFlow,
the gain is small. We used ground-truth tracks and positions to separate
this value from tracking errors; combining PEAT with a tracker is a
natural next step.

%% file: appendix/llm_usage.tex
\section*{LLM Usage Statement}
We used ChatGPT (OpenAI) and Claude (Anthropic) to help write and debug
selected experimental and plotting scripts, create
Figures~\ref{fig:teaser} and~\ref{fig:retrieval_pipeline} from our
designs, check terminology and notation for consistency, correct
typesetting errors, and check bibliography entries against arXiv
and venue pages. We designed the experiments, interpreted the results,
and reviewed all AI-assisted changes. We take full responsibility
for the content of the paper.

%% file: appendix/method_details.tex
\section{Protocol and Implementation Details}
\label{sec:protocol_details}

\subsection{Transit Score $T$}
\label{sec:transit_details}

\textbf{Transit models.}
We keep gaps in $[-120,900]$ seconds. The cameras of I24-3D are mounted on poles, several per pole. There, a camera pair with fewer than ten samples uses a model fit to all camera pairs of the same two poles, if these give at least ten samples. Synthehicle tracklets have no direction label, so $T$ is the time term alone there.

\textbf{KDE rule.}
The bandwidth is $0.9n^{-1/5}$ times the smaller of the sample standard
deviation and the interquartile range divided by 1.34, with a minimum of
one second. We evaluate the density on a grid from $-120$ to $900$ seconds at
0.25-second spacing, add $10^{-6}$ to both densities in the ratio of Sec.~3.2,
and interpolate the penalty linearly between grid points. A gap outside
the grid receives the full penalty.

\textbf{Validation.}
We select the transit variant (the KDE rule or the interval rule) and $\beta\in\{.05,.1,.2,.4,.8,1.6,3.2\}$
by validation mAP of $A{+}\beta T$.
On I24-3D, the transit models for validation are fit to the Scene3 training vehicles with their labels, because the small validation set gives too few pairs of mutual best appearance matches. On CityFlow and Synthehicle, they are fit to the validation gallery without labels, as at evaluation. With FastReID, the KDE rule is selected on I24-3D and the interval rule on Synthehicle; on CityFlow the choice has no effect at evaluation, because no camera pair has a transit model (Sec.~5.1).

\subsection{Coordinates, Sampling, and Features}
\label{sec:neighbor_inputs}
For I24-3D, we use roadway coordinates in feet. On CityFlow, the projection of Sec.~3.3 applies lens correction where provided, and geographic coordinates are converted to local distances in feet. There, we take the first principal direction of the ground
positions of all vehicles in a camera as its along-road axis $a=(a_x,a_y)$ and define its across-road axis as $(-a_y,a_x)$. This axis is one per camera, so it is only
approximate for vehicles that turn or travel on a crossing road. Synthehicle uses world coordinates in meters.

\textbf{Travel direction.} The travel direction of a tracklet is given by the dataset on I24-3D; on CityFlow, it is the sign of the tracklet's motion on the along-road axis of its camera. On Synthehicle, a vehicle is not a neighbor of the target when the velocities of the two both exceed 0.5\,m/s and their dot product is negative. No distance threshold limits the neighbors on any dataset.

\textbf{I24-3D and CityFlow sampling.} The target and neighbor are aligned
by exact shared integer frames. We take up to 16 rounded, uniformly spaced
indices, including endpoints. For target direction $d_q$, the relative position at each sampled frame is
\begin{equation}
\delta p_{qi}=(d_q[x_i-x_q],\ y_i-y_q).
\end{equation}
Only the first axis is flipped, so the across-road sign is not tied to the
travel direction. Relative velocity is a local least-squares slope of
relative position against time, using raw shared frames between adjacent
sampled indices.

\textbf{Synthehicle sampling.} We take 16 uniformly spaced times across the
target tracklet and interpolate both trajectories linearly from the available
1\,Hz position and velocity samples; times outside the neighbor's span are
masked. At speeds of at most 0.5\,m/s, the target's heading is taken from the track's mean moving velocity.

\textbf{Normalization.} Each input channel is standardized with the mean
and standard deviation of the training samples. On I24-3D and CityFlow,
these statistics exclude values outside the 0.1st--99.9th percentiles, and
standardized values are clipped to $[-10,10]$.

\subsection{Appearance Pooling}
\label{sec:appearance_pooling}
Crops are taken from the full single-camera track of a tracklet: up to 8 on I24-3D and up to 16 on CityFlow and Synthehicle. On
CityFlow, tracklets cut from the same track share its feature; on
Synthehicle, each visit of a camera is pooled separately.

\subsection{Architecture and Cost}
\label{sec:pe_details}
\label{sec:context_details}
In Eq.~(3), the learned scalar $\eta$ is constrained to
$(0,2)$. The pair-score MLP (Eq.~(4)) has dimensions
$131\rightarrow16\rightarrow1$. The gate MLP has dimensions
$133\rightarrow32\rightarrow1$ with a sigmoid output; the two appearance margins enter as their minimum and maximum, and two flags indicate whether both or either neighbor has an appearance feature and a valid sample.

\textbf{Cost.} PE is small. On every dataset it has 52,597 parameters: 4,672 in the relation encoder, 43,604 in the attention and the pair-score MLP, and 4,321 in the gate. Given the appearance features, it scores 1.4 to 1.7 million query--candidate pairs per second on one NVIDIA H100 GPU.

\subsection{Objectives and Optimization}
\label{sec:loss_details}
\textbf{Stage 1, appearance.}
FastReID, the base appearance encoder, starts from a public VeRi-776
checkpoint. I24-3D and CityFlow use 1,000 updates, evaluating validation appearance mAP every
250 updates. Synthehicle uses up to 40 epochs, validates
every five epochs on Town05 (mAP averaged over scenes), and stops after four
evaluations without improvement once at least 20 epochs have elapsed. These runs use weight decay $5\times10^{-4}$, batches of 16 vehicles with four crops each, and a triplet margin of 0.3. The other eleven encoders use the same training data, batches, loss and selection rule. The lower learning rates (Sec.~4) are $5\times10^{-6}$ for CLIP-ReID and PCL-CLIP, $10^{-5}$ for PBR-ReID and $3.5\times10^{-6}$ for VehicleNet, whose features collapsed at the default rate.

\textbf{Training pairs.}
I24-3D and CityFlow reuse fixed lists of training pairs. Targets are training tracklets with at least one neighbor and an appearance feature.
Positives are all unordered same-identity pairs in different cameras.
Negatives are sampled uniformly without replacement within each unordered
camera pair from different-identity, cross-camera pairs.
The sample count in each camera pair equals the count from a reference
pool formed by taking each target's ten most appearance-similar tracklets of other vehicles
and deduplicating unordered pairs. The lists remain
fixed across ablation variants and appearance encoders.

For Synthehicle, we sample up to four anchor tracklets
per training identity without replacement. Each anchor
with a cross-camera positive is paired with one randomly chosen positive.
It also receives three negatives: the most appearance-similar tracklet
among up to 128 sampled different-identity tracks in the same scene,
a random different-identity track in that scene, and a random track from
another training scene. Pairs are generated once and reused across seeds.
Stage 3 uses the same training pairs, with the identity labels of their neighbors.

\textbf{Pair weights.}
Let $N$ be the number of training pairs and $N_y$ the number with label $y_{qg}=y$. On I24-3D and CityFlow, we define a factor $b_{qg}$ as $1/n^+_u$ for a positive pair of identity $u$, and
$\tfrac12(1/n^-_u+1/n^-_v)$ for a negative pair of identities $u,v$.
Here $n^+_u$ counts positive pairs of $u$, and $n^-_u$ counts negative
pairs incident on $u$. With $\bar b_y$ the mean factor within class $y$,
the fixed weight is $w_{qg}=N b_{qg}/(2N_y\bar b_y)$.
Synthehicle uses class balancing alone,
$w_{qg}=N/(2N_y)$, after the per-identity anchor sampling above.
Both rules give equal total weight to positive and negative pairs.
For a minibatch $\mathcal B$, the target-match loss, the WBCE term of Eq.~(7), is
\begin{equation}
\mathcal L_{\mathrm{target}}=
\frac{\sum_{(q,g)\in\mathcal B}w_{qg}\,
\operatorname{BCE}(4C(q,g),y_{qg})}
{\sum_{(q,g)\in\mathcal B}w_{qg}+10^{-12}}.
\end{equation}
Neither $A$ nor $T$ is added to the logit.

\textbf{Correspondence and gate supervision.}
The target of the correspondence loss is uniform over the candidate's neighbors with the same identity. The loss is the cross-entropy between
this target and the attention averaged over the four heads. The losses of the neighbors with a counterpart and of those without are averaged with equal weight, and then the two directions are averaged.
In stage 3, the loss covers the pairs of neighbors that both have a valid sample. For each direction and each label $y_{qg}$, a $w_{qg}$-weighted mean loss is computed separately for $z_{ij}=1$ and $z_{ij}=0$, and these terms are averaged equally.

\textbf{Optimization.}
Stages 2 and 3 use AdamW with weight decay 0.01, batch size 256, and
gradient clipping at 1.

\subsection{Validation}
\label{sec:appearance_inputs}
With the transit variant and $\beta$ fixed (\cref{sec:transit_details}), we search
$\gamma\in\{0,.05,.1,.2,.3,.5,.75,1\}$ and $t\in\{0,.25,.5,.75,1\}$
jointly. We run this search once for $A$ and once for $A{+}\beta T$.
With FastReID, I24-3D selects $(\gamma,t)=(.2,.75)$, CityFlow $(.3,1)$ and
Synthehicle $(.5,.75)$.

%% file: appendix/evaluation_details.tex
\section{Evaluation Details}
\label{sec:partition_details}
\label{sec:additional_evaluation}

\textbf{Split construction.}
I24-3D Scene3 and CityFlow S05 are split by vehicle identity,
stratifying by travel direction and the number of cameras observing the
vehicle, so all tracklets of a vehicle are in one split. Synthehicle assigns every scene of a town,
including its weather and topology variants, to the same split.

\textbf{Split sizes.} Table~1 gives the vehicles and queries of each set. I24-3D Scene3 has 1,804 training and 307 validation tracklets, with 303 validation queries. CityFlow has 1,877/424/427 tracklets for training/validation/evaluation, and Synthehicle 9,088/2,613/6,268. The Synthehicle evaluation towns have 24 scenes and 1,700 vehicles, counted per scene; the 1,382 of Tab.~1 are those with a true match in another camera.

\textbf{Galleries.} On Synthehicle, the gallery contains the tracklets of all scenes of a split, so tracklets of other scenes act as distractors.

\textbf{Tracklets.}
A tracklet has at least three frames on I24-3D and five on CityFlow and Synthehicle. On I24-3D, every vehicle has exactly one tracklet per camera.

\textbf{Statistical scope.}
Intervals are percentile intervals of a paired bootstrap that resamples vehicles, not tracklets; on Synthehicle, vehicles are resampled within each scene. Queries that travel together share neighbors and galleries, and resampling vehicles does not fully remove this dependence. Intervals condition on the three seeds of PE, the appearance encoder and the selected settings.

%% file: appendix/additional_results.tex
\section{Additional Results}
\label{sec:core_additional_checks}
\subsection{Analyses with PBR-ReID}
\label{sec:pbr_analyses}
\input{figures/lookalike_pbr}
\input{figures/shared_neighbors_pbr}
We repeat the analyses of Secs.~5.2 and 5.3 with PBR-ReID. The definitions and groups are unchanged; only the encoder, its transit model and its PE models change. \Cref{fig:lookalike_pbr} groups the queries by their number of look-alikes, and \cref{fig:shared_pbr} groups the positive pairs by their number of shared neighbors; the gain grows with this number on all four sets. Two things differ from FastReID. The gains on I24-3D are smaller, because the encoder alone
is stronger. And no CityFlow query has more than 20 look-alikes, so that
group is empty in \cref{fig:lookalike_pbr}.

\subsection{Additional Ablation Variants}
\label{sec:ablation_full}
\input{tables/ablation_full}
\Cref{tab:ablation_full} lists more variants; Tab.~4 is a subset of it. The retrained variants repeat stages 2 and 3 of Sec.~3.5 with three seeds. The other variants change how the trained model is used at inference. Every
variant selects $\gamma$ and $t$ on validation data over the range of
\cref{sec:appearance_inputs}. \Cref{sec:partition_details} describes how the intervals are computed.

\textbf{Variants.}
Section~5.4 describes the variants of Tab.~4. \emph{W/o relative velocity} marks every relative velocity as unavailable. \emph{W/o pair score} sets $e_{ij}=1$. \emph{Pair score w/o margins} sets the two appearance margins in Eq.~(4) to zero, \emph{pair score w/o appearance} also sets $s_{ij}$ to zero there, and \emph{attention w/o appearance} removes the term $\eta\,s_{ij}$ from Eq.~(3).
\emph{W/o Null} removes the Null option from the attention; weight removed
by the gate is still discarded. \emph{One neighbor} to \emph{three
neighbors} retrain with that many neighbors; like \emph{nearest 1} to \emph{nearest 4}, they keep the neighbors with the smallest mean distance over the sampled positions. The inference-only \emph{w/o Null} variant renormalizes the
attention over the candidate's neighbors, which also removes the effect of the gate; the retrained variant is the cleaner test. \emph{W/o negative pair scores} sets negative $e_{ij}$ to zero. \emph{One-to-one attention} keeps only the weights of the one-to-one assignment between the two neighbor sets that has the largest total weight. \emph{One direction} uses $D(q,g)$ or $D(g,q)$ alone in Eq.~(6). \emph{Mean instead of sum} divides each direction of $D$ by its number of neighbors.

\textbf{Reading the table.}
Several choices change little. Null, the correspondence loss
$\mathcal L_{\mathrm{corr}}$ and the number of attention heads change mAP
by less than one point on every set, and without $\mathcal L_{\mathrm{corr}}$ mAP is slightly higher on I24-3D. Averaging instead of summing is slightly better on I24-3D when this is changed at inference only, with $\gamma$ at the upper end of its
range, and slightly worse when the model is retrained. Given PE, adding transit time raises mAP by 3.65 points on Scene1 and changes it little on the other sets. On CityFlow, all PE variants differ from the full model by less than one mAP point.

\textbf{Wider search range.}
Variants marked $\dagger$ select $\gamma$ at the upper end of the range,
which can understate their mAP. We therefore repeated the selection for every
variant with $\gamma$ up to 5. The selected value changes for four variants. Without
the pair score, Synthehicle rises from 61.93 to 66.60, a difference of $-$4.32 [$-$4.86, $-$3.79] to the full model. With the mean instead of the sum at inference, Synthehicle rises from 69.01 to 71.02, a difference of $+$0.11 [$-$0.13, $+$0.34]. Without relative motion, Scene1, Scene2 and CityFlow
move to 74.69, 36.57 and 68.77. With the nearest neighbor only, Scene1,
Scene2 and Synthehicle move to 74.96, 44.04 and 59.01. No conclusion of
Sec.~5.4 changes.

\subsection{Success and Failure Cases}
\label{sec:retrieval_cases}
\input{figures/retrieval_cases}
\Cref{fig:retrieval_cases} follows three queries of I24-3D Scene1 through
$A$, $A{+}T$ and PEAT. We selected them for illustration; they are not
typical cases. The two success cases are among the queries with the largest
gains in AP. The failure case is one of the two queries for which $A{+}T$ ranks a true match first and
PEAT ranks a false candidate first with all three seeds.

\textbf{Success.} In the first case, $A$ and $A{+}T$ rank two true matches first, but false
candidates follow from rank 3, and the AP is 19.0\% and 32.0\%. PEAT ranks all 13 true matches
first with every seed, so the AP is 100\%. In the second case, the five candidates that $A$ ranks
first are all false, and the first true match is at rank 24; with $A{+}T$ it is at rank 4.
PEAT ranks four true matches first with every seed, and for the seed shown the AP rises
from 27.3\% to 96.7\%. In both cases, the true match that is shown shares four of its
five neighbors with the query.

\textbf{Failure.} $A$ and $A{+}T$ rank three true matches first.
With PEAT, the first true match is at rank 2 or 4, depending on the seed.
For the seed shown in \cref{fig:retrieval_cases}, the three highest-ranked
candidates under PEAT are all tracklets of one other vehicle. This
vehicle is itself a neighbor of the query (purple
frame): a look-alike that travels right next to it. The two vehicles
share surrounding traffic, so the neighbors do not tell them apart.

\subsection{Limitations}
\label{sec:limitations}
Surrounding traffic does not uniquely identify a target vehicle.
Nearby look-alikes can share many neighbors, so the neighbors
may support an incorrect match instead of resolving the ambiguity,
as in the failure case of \cref{fig:retrieval_cases}.
The benefit also depends on neighbors persisting across observations:
when few neighbors are shared, they add little evidence, and PEAT
can reduce retrieval accuracy.

%% file: figures/lookalike_pbr.tex
\begin{figure*}[!t]
\centering
\includegraphics[width=\textwidth]{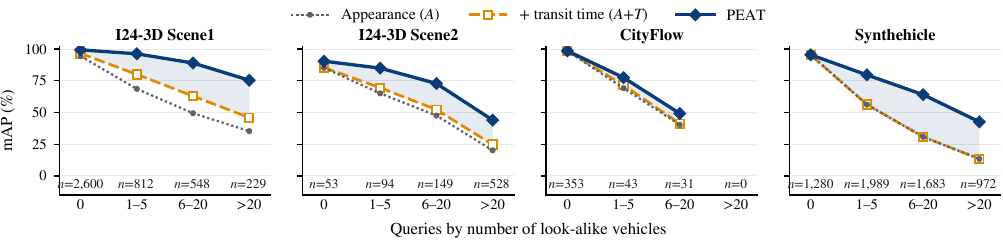}
\caption{\textbf{Neighbors help where appearance cannot tell vehicles
apart} (mAP, \%; PBR-ReID). A look-alike is another
vehicle that looks at least as similar to the query as its true matches
do on average. The $x$-axis groups the queries by their number of
look-alikes; $n$ is the number of queries in a group, and the $y$-axis is
their mAP. Shading: gain from neighbors.}
\label{fig:lookalike_pbr}
\end{figure*}

%% file: figures/shared_neighbors_pbr.tex
\begin{figure*}[!t]
\centering
\includegraphics[width=\textwidth]{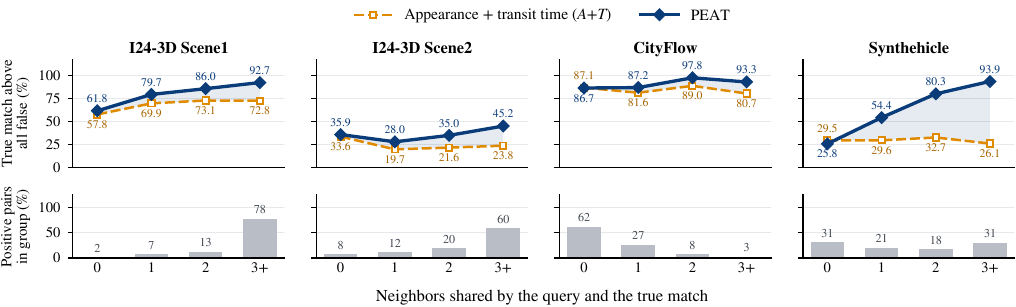}
\caption{\textbf{The gain grows with the number of shared neighbors}
(PBR-ReID). Positive pairs (a query and one of its true
matches) are grouped by the number of neighbors that the two share. Top: percentage of
pairs whose true match ranks above every false candidate. Bottom:
percentage of each set's pairs in each group. The last CityFlow group has
only 114 pairs, so its value is uncertain. Shading: gain from neighbors.}
\label{fig:shared_pbr}
\end{figure*}

%% file: tables/ablation_full.tex
\begin{table*}[t]
\centering
\caption{\textbf{All ablation variants} (FastReID; mAP, \%). $\Delta$: difference to the full model with its 95\% interval (2{,}000 bootstrap draws over vehicles). Every variant selects $\gamma$ and $t$ on validation data. $\dagger$: $\gamma$ is selected at the upper end of the search range. $\ast$: this variant also removes the effect of the link gate.}
\label{tab:ablation_full}
\scriptsize
\setlength{\tabcolsep}{1.4pt}
\begin{tabular}{@{}lr@{\hspace{4pt}}lr@{\hspace{4pt}}lr@{\hspace{4pt}}lr@{\hspace{4pt}}l@{}}
\toprule
 & \multicolumn{2}{c}{I24-3D Scene1} & \multicolumn{2}{c}{I24-3D Scene2} & \multicolumn{2}{c}{CityFlow} & \multicolumn{2}{c}{Synthehicle} \\
Variant & mAP & $\Delta$ & mAP & $\Delta$ & mAP & $\Delta$ & mAP & $\Delta$ \\
\midrule
\multicolumn{9}{l}{\emph{Score}} \\
$A$ & 52.63 & $-38.08$ {\tiny[$-39.9$, $-36.3$]} & 29.13 & $-34.92$ {\tiny[$-37.8$, $-32.0$]} & 67.26 & $-1.42$ {\tiny[$-3.5$, $+0.9$]} & 48.88 & $-22.04$ {\tiny[$-23.3$, $-20.8$]} \\
$A{+}T$ & 69.59 & $-21.11$ {\tiny[$-22.4$, $-19.8$]} & 35.18 & $-28.87$ {\tiny[$-31.8$, $-25.8$]} & 67.79 & $-0.89$ {\tiny[$-1.9$, $+0.2$]} & 48.94 & $-21.98$ {\tiny[$-23.2$, $-20.8$]} \\
$A{+}$PE & 87.06 & $-3.65$ {\tiny[$-4.2$, $-3.1$]} & 64.82 & $+0.77$ {\tiny[$-0.6$, $+2.1$]} & 67.87 & $-0.81$ {\tiny[$-2.5$, $+1.0$]} & 70.91 & $0.00$ {\tiny[$0.0$, $0.0$]} \\
PEAT ($A{+}T{+}$PE) & 90.70 & -- & 64.05 & -- & 68.68 & -- & 70.91 & -- \\
\midrule
\multicolumn{9}{l}{\emph{Retrained variants}} \\
w/o relative motion & 73.85$^\dagger$ & $-16.86$ {\tiny[$-18.0$, $-15.6$]} & 36.51$^\dagger$ & $-27.54$ {\tiny[$-30.4$, $-24.5$]} & 68.58$^\dagger$ & $-0.11$ {\tiny[$-0.9$, $+0.8$]} & 65.64$^\dagger$ & $-5.28$ {\tiny[$-6.0$, $-4.6$]} \\
w/o neighbor appearance & 85.96 & $-4.74$ {\tiny[$-5.2$, $-4.2$]} & 59.76 & $-4.29$ {\tiny[$-5.7$, $-3.1$]} & 68.51 & $-0.17$ {\tiny[$-0.9$, $+0.7$]} & 57.87 & $-13.04$ {\tiny[$-14.0$, $-12.2$]} \\
w/o relative velocity & 89.90 & $-0.80$ {\tiny[$-1.1$, $-0.5$]} & 61.88 & $-2.17$ {\tiny[$-3.4$, $-1.1$]} & 69.18 & $+0.50$ {\tiny[$-0.4$, $+1.5$]} & 69.96 & $-0.95$ {\tiny[$-1.3$, $-0.6$]} \\
w/o pair score & 84.08 & $-6.62$ {\tiny[$-7.3$, $-6.0$]} & 50.29 & $-13.76$ {\tiny[$-15.4$, $-12.0$]} & 68.68 & $0.00$ {\tiny[$-1.0$, $+1.2$]} & 61.93$^\dagger$ & $-8.98$ {\tiny[$-9.8$, $-8.2$]} \\
Pair score w/o margins & 90.54 & $-0.16$ {\tiny[$-0.2$, $-0.1$]} & 64.12 & $+0.07$ {\tiny[$0.0$, $+0.2$]} & 68.05 & $-0.63$ {\tiny[$-1.0$, $-0.3$]} & 69.41$^\dagger$ & $-1.50$ {\tiny[$-1.8$, $-1.2$]} \\
Pair score w/o appearance & 90.46 & $-0.25$ {\tiny[$-0.3$, $-0.2$]} & 64.13 & $+0.08$ {\tiny[$0.0$, $+0.2$]} & 67.95 & $-0.73$ {\tiny[$-1.1$, $-0.4$]} & 66.83$^\dagger$ & $-4.08$ {\tiny[$-4.6$, $-3.6$]} \\
Attention w/o appearance & 90.46 & $-0.25$ {\tiny[$-0.3$, $-0.2$]} & 63.66 & $-0.39$ {\tiny[$-0.5$, $-0.2$]} & 68.73 & $+0.05$ {\tiny[$-0.1$, $+0.2$]} & 70.84 & $-0.07$ {\tiny[$-0.2$, $0.0$]} \\
w/o Null & 90.51 & $-0.19$ {\tiny[$-0.3$, $0.0$]} & 63.74 & $-0.31$ {\tiny[$-0.7$, $+0.1$]} & 68.91 & $+0.23$ {\tiny[$-0.2$, $+0.7$]} & 70.32 & $-0.59$ {\tiny[$-0.9$, $-0.3$]} \\
w/o $\mathcal L_{\mathrm{corr}}$ & 90.94 & $+0.23$ {\tiny[$+0.1$, $+0.3$]} & 64.30 & $+0.25$ {\tiny[$-0.2$, $+0.7$]} & 68.47 & $-0.21$ {\tiny[$-0.6$, $+0.3$]} & 70.40 & $-0.52$ {\tiny[$-0.8$, $-0.3$]} \\
One attention head & 90.87 & $+0.16$ {\tiny[$0.0$, $+0.3$]} & 64.14 & $+0.09$ {\tiny[$-0.6$, $+0.8$]} & 68.72 & $+0.04$ {\tiny[$-0.1$, $+0.2$]} & 70.76 & $-0.15$ {\tiny[$-0.3$, $-0.1$]} \\
Mean instead of sum & 89.91 & $-0.79$ {\tiny[$-1.0$, $-0.5$]} & 63.47 & $-0.58$ {\tiny[$-1.2$, $+0.1$]} & 68.93 & $+0.25$ {\tiny[$-0.2$, $+0.8$]} & 69.12$^\dagger$ & $-1.80$ {\tiny[$-2.1$, $-1.5$]} \\
One neighbor & 75.62 & $-15.09$ {\tiny[$-16.3$, $-13.9$]} & 42.94 & $-21.11$ {\tiny[$-24.0$, $-18.4$]} & 68.44 & $-0.24$ {\tiny[$-0.9$, $+0.3$]} & 59.43 & $-11.49$ {\tiny[$-12.5$, $-10.5$]} \\
Two neighbors & 82.97 & $-7.73$ {\tiny[$-8.5$, $-6.9$]} & 52.47 & $-11.58$ {\tiny[$-13.5$, $-9.7$]} & 68.98 & $+0.30$ {\tiny[$-0.2$, $+0.9$]} & 66.51 & $-4.40$ {\tiny[$-5.0$, $-3.8$]} \\
Three neighbors & 87.09 & $-3.61$ {\tiny[$-4.1$, $-3.1$]} & 59.61 & $-4.44$ {\tiny[$-6.0$, $-3.1$]} & 69.05 & $+0.36$ {\tiny[$+0.2$, $+0.6$]} & 68.96 & $-1.95$ {\tiny[$-2.4$, $-1.6$]} \\
\midrule
\multicolumn{9}{l}{\emph{Changed at inference only}} \\
w/o link gate ($t=0$) & 87.38 & $-3.32$ {\tiny[$-3.7$, $-2.9$]} & 60.78 & $-3.27$ {\tiny[$-4.6$, $-2.1$]} & 68.52 & $-0.16$ {\tiny[$-1.0$, $+0.8$]} & 68.00 & $-2.91$ {\tiny[$-3.3$, $-2.5$]} \\
Mean instead of sum & 91.34$^\dagger$ & $+0.64$ {\tiny[$+0.4$, $+0.9$]} & 64.80$^\dagger$ & $+0.75$ {\tiny[$+0.1$, $+1.5$]} & 68.95$^\dagger$ & $+0.26$ {\tiny[$0.0$, $+0.7$]} & 69.01$^\dagger$ & $-1.90$ {\tiny[$-2.3$, $-1.5$]} \\
w/o negative pair scores & 88.75 & $-1.95$ {\tiny[$-2.2$, $-1.7$]} & 58.92 & $-5.13$ {\tiny[$-5.9$, $-4.3$]} & 68.68 & $0.00$ {\tiny[$-0.6$, $+0.7$]} & 70.36 & $-0.56$ {\tiny[$-0.7$, $-0.4$]} \\
w/o Null$^{\ast}$ & 86.22 & $-4.49$ {\tiny[$-5.0$, $-4.0$]} & 58.30 & $-5.75$ {\tiny[$-7.0$, $-4.6$]} & 68.19 & $-0.49$ {\tiny[$-1.0$, $+0.1$]} & 67.69 & $-3.23$ {\tiny[$-3.7$, $-2.8$]} \\
One-to-one attention & 89.54 & $-1.16$ {\tiny[$-1.3$, $-1.0$]} & 60.99 & $-3.06$ {\tiny[$-3.8$, $-2.3$]} & 68.72 & $+0.04$ {\tiny[$-0.2$, $+0.3$]} & 70.83 & $-0.08$ {\tiny[$-0.3$, $+0.1$]} \\
One direction ($q\to g$) & 90.00 & $-0.70$ {\tiny[$-0.9$, $-0.6$]} & 62.26 & $-1.79$ {\tiny[$-2.3$, $-1.3$]} & 68.78 & $+0.10$ {\tiny[$-0.1$, $+0.4$]} & 70.31 & $-0.60$ {\tiny[$-0.8$, $-0.4$]} \\
One direction ($g\to q$) & 90.47 & $-0.23$ {\tiny[$-0.4$, $-0.1$]} & 63.39 & $-0.66$ {\tiny[$-1.1$, $-0.2$]} & 68.65 & $-0.03$ {\tiny[$-0.2$, $+0.1$]} & 70.31 & $-0.60$ {\tiny[$-0.7$, $-0.5$]} \\
nearest 1 & 73.61 & $-17.10$ {\tiny[$-18.3$, $-15.9$]} & 42.33 & $-21.72$ {\tiny[$-24.6$, $-18.7$]} & 68.59$^\dagger$ & $-0.09$ {\tiny[$-0.6$, $+0.4$]} & 58.38$^\dagger$ & $-12.53$ {\tiny[$-13.6$, $-11.5$]} \\
nearest 2 & 83.88 & $-6.82$ {\tiny[$-7.6$, $-6.1$]} & 56.22 & $-7.83$ {\tiny[$-9.8$, $-6.0$]} & 69.00 & $+0.32$ {\tiny[$-0.1$, $+0.9$]} & 66.23 & $-4.69$ {\tiny[$-5.3$, $-4.1$]} \\
nearest 3 & 87.19 & $-3.51$ {\tiny[$-4.0$, $-2.9$]} & 61.52 & $-2.53$ {\tiny[$-4.3$, $-1.0$]} & 69.05 & $+0.37$ {\tiny[$+0.1$, $+0.7$]} & 68.94 & $-1.98$ {\tiny[$-2.4$, $-1.6$]} \\
nearest 4 & 89.60 & $-1.10$ {\tiny[$-1.3$, $-0.9$]} & 62.51 & $-1.54$ {\tiny[$-2.3$, $-0.8$]} & 68.82 & $+0.14$ {\tiny[$0.0$, $+0.5$]} & 70.07 & $-0.84$ {\tiny[$-1.1$, $-0.6$]} \\
\bottomrule
\end{tabular}
\end{table*}

%% file: figures/retrieval_cases.tex
\begin{figure*}[!t]
\centering
\includegraphics[width=\textwidth]{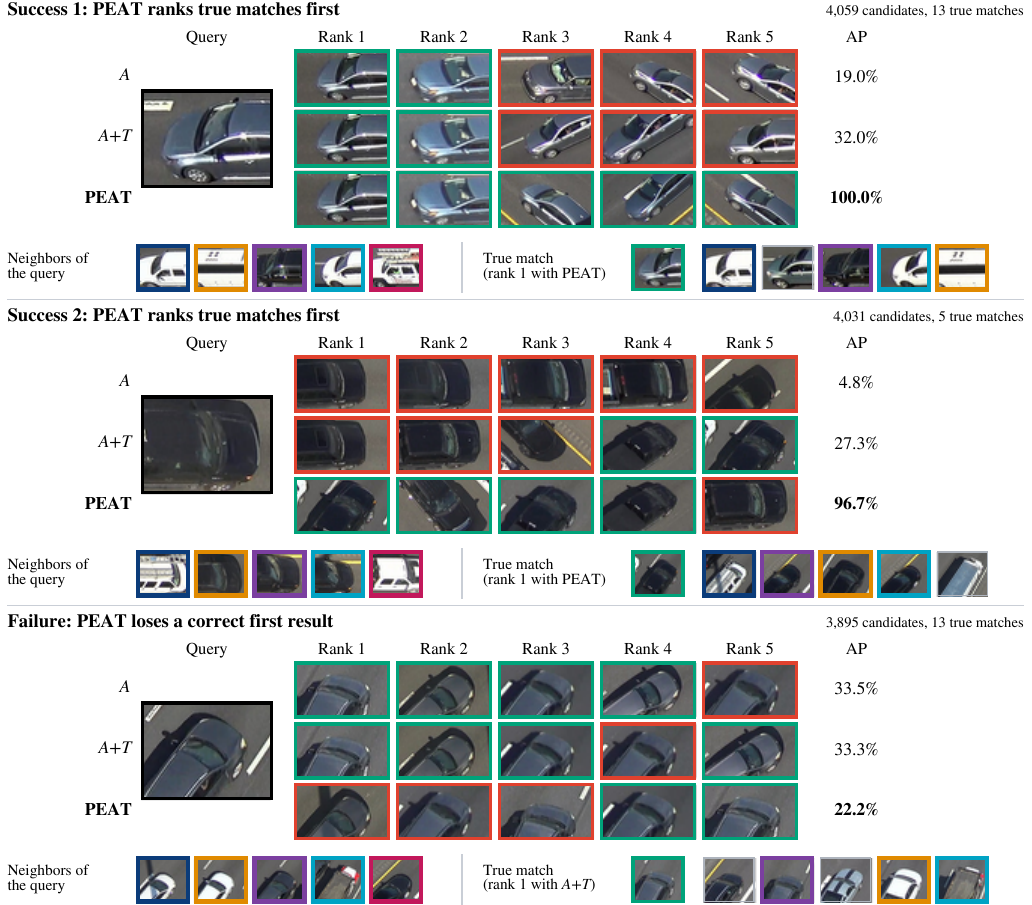}
\caption{\textbf{Retrieval with $A$, $A{+}T$ and PEAT} (I24-3D Scene1,
FastReID; three queries selected for illustration). Each row shows the five
highest-ranked candidates of one score and the average precision (AP) of the
query. Green: true match; red: false candidate. Below each query are its
neighbors, and a true match with its neighbors; a frame of the same color
marks the same vehicle. The PEAT rows show the first of the three seeds.}
\label{fig:retrieval_cases}
\end{figure*}